\documentclass[letterpaper, 10 pt, conference]{ieeeconf}

\usepackage{bm}
\usepackage{amsmath,amsfonts}

\usepackage{algorithm}
\usepackage{algorithmic}
\usepackage{caption}
\usepackage{cuted}
\usepackage{capt-of}
\usepackage{subcaption}
\usepackage{textcomp}
\usepackage{stfloats}
\usepackage{pifont}
\usepackage{cite}
\usepackage{svg}
\usepackage{cuted}
\usepackage{booktabs}
\usepackage{multirow}
\makeatletter
\let\NAT@parse\undefined
\makeatother
\usepackage{hyperref}
\hypersetup{
    colorlinks=true,
    linkcolor=blue,
    citecolor=blue,
    urlcolor=red
}
\usepackage{url}
\usepackage{verbatim}
\usepackage{graphicx}
\usepackage{xcolor}
\def\BibTeX{{\rm B\kern-.05em{\sc i\kern-.025em b}\kern-.08em
        T\kern-.1667em\lower.7ex\hbox{E}\kern-.125emX}}
\usepackage{balance}
\usepackage{pifont}

\title{\LARGE \bf
A Residual-Stabilized Reduced-Order Newtonian FSI Framework for Underwater Tendon-Driven Continuum Robots}
\newif\ifralreview
\ralreviewfalse          

\ifralreview
    \author{Anonymous Authors}

\else
  \author{%
        Zhenye Luo$^{}$,
        Siyi Ma$^{}$,
        Fangju Yang$^{}$,
        Yuhao Wang$^{}$,
        Cesare Stefanini$^{*}$,
        Ke Wu$^{*}$%
        \thanks{%
            $^{1}$Department of Robotics,
            Mohamed bin Zayed University of Artificial Intelligence,
            Masdar City, Abu Dhabi, United Arab Emirates.%
        }%
    }

\fi

\begin{document}


\twocolumn[{%
\renewcommand\twocolumn[1][]{#1}%
\maketitle
\thispagestyle{empty}
\pagestyle{empty}


}]

\begin{abstract}
Predicting underwater continuum robot motion and the surrounding flow
is challenging because body deformation changes the flow, which in turn
changes the loads on the robot. We present a Newtonian fluid–structure interaction (FSI) framework that couples tendon-driven continuum robot dynamics with the incompressible Navier–Stokes equations to predict robot deformation and the surrounding fluid field. Robot motion enters
the fluid equations through immersed-boundary method with direct forcing at the moving surface and volume penalization within the body. In the reverse direction, pressure and viscous stresses from the computed flow are mapped to generalized loads on the robot. Galerkin projection reduces both subsystems to modal equations, and first-order residual stabilization limits drift in the projected dynamics and incompressibility constraint
during explicit time stepping. At matched time steps, the proposed method
runs $1.69$--$1.97$ times as fast as the spatial-discretization baseline
and achieves an average real-time rate in the tested simulations. In water-tank tests, we evaluate the predicted velocity vectors against particle image velocimetry measurements. The proposed method reduces the normalised root-mean-square error (NRMSE) by $76.5$--$84.9\%$ relative to a buoyancy, drag, and added-mass model paired with a spatial flow solver. Against the same
baseline, it reduces centreline NRMSE by $1.7\%$ under a slow ramp
input and by $21.0\%$ under a rapid step input. Relative to the
spatial-discretization baseline, our method reduces
velocity-vector NRMSE by $9.4\%$ (slow ramp) and $14.8\%$ (rapid
step), with corresponding reductions of $1.0\%$ and $9.2\%$ in
centreline NRMSE.
\end{abstract}


\vspace{-2mm}
\section{Introduction}
\label{sec:intro}

The continuous deformation and structural compliance of continuum
robots make them attractive for manipulation%
~\cite{webster2010design,rus2015design}.
Underwater applications include in situ
sensing~\cite{li2023underwaterspectral},
sampling~\cite{sourkounis2024deepsea}, and
vehicle-mounted manipulation~\cite{sitler2025continuumuvms}. In these applications,
the motion of tendon-driven continuum robots (TDCRs) depends on
both tendon actuation and hydrodynamic loading~\cite{renda2014dynamic}.
As the robot deforms, it alters the surrounding flow, whose
pressure and viscous stresses in turn affect the robot's
motion~\cite{griffith2020immersed}. Joint prediction of robot
deformation and flow therefore depends on how this interaction
is modeled.

Buoyancy, drag, and added-mass (BDA) terms represent hydrodynamic
loads directly in the robot dynamics and support deformation
prediction without resolving the surrounding
flow~\cite{renda2014dynamic}. Computational fluid dynamics can
resolve the flow and hydrodynamic loads around a moving body,
but a prescribed-motion formulation takes the body motion as an
input~\cite{zhang2022fishrobot}. Two-way fluid--structure
interaction (FSI) closes this loop by using the computed fluid
loads to determine the structural response and updating the flow
as the body deforms. This approach has been demonstrated for
active-strain soft swimmers~\cite{lin2019softswimmer} and
underwater fluidic actuators~\cite{xavier2023softactuator}.
Cosserat rod formulations have also been coupled to viscous
flow to simulate large deformations of slender
structures~\cite{tschisgale2020immersed,tekinalp2025self},
and coupled simulation has supported gait optimization for
articulated swimmers~\cite{lee2025unifiedframeworksimulatingstronglycoupled}.
For underwater TDCRs, the computational challenge is to advance
both the deforming robot and the surrounding flow efficiently
while updating the exchange of motion and loads at the moving
interface.

Two numerical choices shape a coupled FSI simulation: how the
moving interface is represented and how the flow is discretized~\cite{hou2012numerical}.
Body-fitted arbitrary Lagrangian--Eulerian formulations track the
interface with a moving fluid mesh~\cite{turek2006proposal}.
Immersed-boundary methods represent the moving body on a fixed
fluid grid~\cite{peskin2002immersed}, where projection and direct
forcing provide ways to impose the interface velocity
condition~\cite{taira2007immersed,uhlmann2005directforcing}.
In robotics, grid-based flow solvers have supported learning
for articulated swimmers~\cite{liu2022fishgym} and differentiable
force prediction~\cite{lee2023aquarium}, while particle-based
solvers have modeled two-way interaction with rigid-body
robots~\cite{angelidis2025sph}. Resolving finer flow features in
these formulations generally requires more grid cells or particles,
increasing the number of fluid unknowns advanced at each time step.

Model reduction can lower the cost of advancing both the robot
and the flow. For continuum robots, strain parameterization and
Ritz approximations yield compact structural
models~\cite{boyer2021dynamics,sadati2017control}, while projection
and hyperreduction accelerate finite-element
simulations~\cite{goury2018fast}. For incompressible flow, proper
orthogonal decomposition and Galerkin projection reduce the
number of flow variables~\cite{stabile2018finitevolume}.
As an underwater TDCR bends, the hydrodynamic load on each
bending mode depends on body deformation and the surrounding
flow, as in modal models of flexible robotic
fins~\cite{paifelman2024fluid}. In an elastic-piston benchmark,
advancing the structure with the previous fluid load caused
nonphysical growth in the oscillation
amplitude~\cite{jaiman2011combined}. Integrating a differentiated
FSI constraint can also allow the numerical solution to drift
from the original constraint~\cite{matthies2006algorithms}.
For underwater TDCRs, the challenge is to satisfy the robot
dynamics, fluid momentum, and discrete incompressibility
constraint as the interface loads evolve.

To address the challenges and gaps, we develop a Newtonian FSI framework that predicts the deformation of an underwater TDCR and the surrounding flow-velocity field from tendon inputs and flow boundary conditions. We formulate and evaluate the framework in a planar
setting. The main contributions are as follows.

\begin{itemize}
    \item \textbf{Two-way coupling across a deforming interface.}
    We couple TDCR dynamics with incompressible Navier--Stokes
    flow. In our immersed boundary formulation, direct forcing imposes no slip at the moving interface, while volume penalization drives the fluid velocity within the body toward the local robot velocity. We map the surface traction obtained from the computed pressure and viscous stresses to generalized loads on the robot.
  \item \textbf{Residual-stabilized explicit simulation of the reduced-order robot-fluid system with analytical derivatives.} After Galerkin projection, we prescribe first-order stabilization for the
robot-dynamics, fluid-momentum, and incompressibility residuals.
Analytical differentiation of these residuals gives the modal time
derivatives for explicit integration. Across all three cases, the
residuals remain near roundoff. At matched time steps, the proposed
method runs $1.69$--$1.97$ times as fast as the spatial-discretization
baseline and keeps pace with simulated time on average.

    \item \textbf{Joint experimental validation of robot deformation and flow.}
We compare predicted robot centrelines and flow-velocity fields with
water-tank measurements under slow-ramp and rapid-step actuation.
Relative to the spatial-discretization baseline, the proposed method
reduces velocity-vector normalised root-mean-square error (NRMSE)
by $9.4$--$14.8\%$ and centreline NRMSE by $1.0$--$9.2\%$.
Relative to the BDA-based baseline, the corresponding reductions
are $76.5$--$84.9\%$ and $1.7$--$21.0\%$.
\end{itemize}

\begin{figure*}[!t]
\centering
\includegraphics[width=0.85\linewidth]{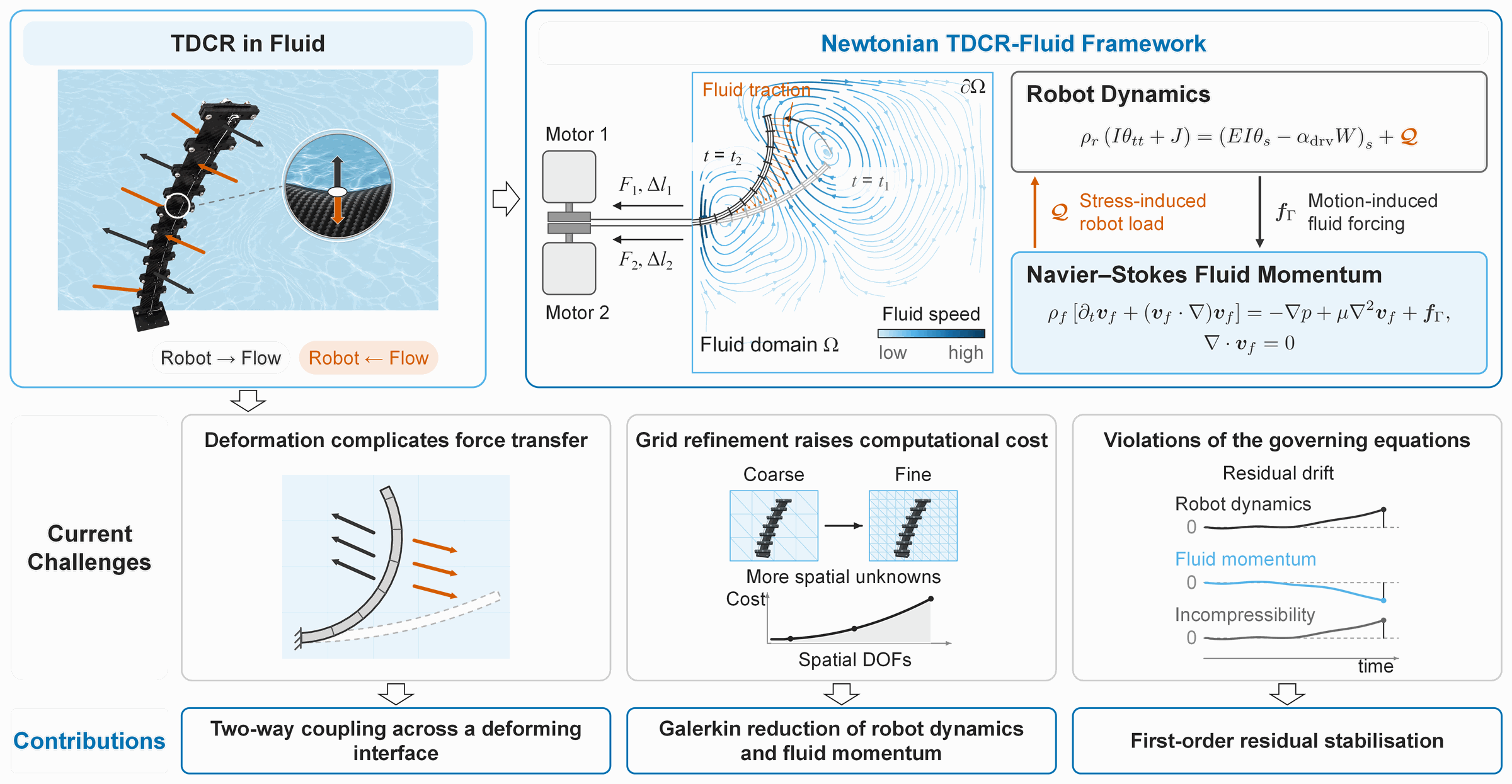}
\caption{\textbf{Motivation and schematic diagram of proposed FSI Newtonian framework.} }
\label{fig:model_pipeline}
\end{figure*}

\section{Methodology}
\label{sec:modeling}
\label{sec:method}
\vspace{-2mm}
The Newtonian formulation couples the robot dynamics and the incompressible Navier–Stokes momentum through the loads acting on each subsystem where the moving robot surface drives the
surrounding flow, whose pressure and viscous stresses in turn
load the robot. We retain this two-way interaction in the robot
and fluid modal equations and derive explicit time updates by
analytically differentiating their residuals and imposing
first-order stabilization.

\subsection{Robot Dynamics and Modal Reduction}
\label{subsec:robot_model}

Following~\cite{11685325}, we describe the planar TDCR
by its backbone tangent angle $\theta(s,t)$, where $s\in[0,L]$
is arc length, $L$ is the robot length, and $t$ is time.
Taking the fixed base tangent as the reference gives
$\theta(0,t)=0$. The centreline follows from the base position
$\bm P_0$ as
\begin{equation}
\mbox{\small$\displaystyle
\bm P_c(s,t)=\bm P_0+\int_0^s
\begin{bmatrix}
\cos\theta(\xi,t)\\ \sin\theta(\xi,t)
\end{bmatrix}
\,\mathrm{d}\xi .
$}
\label{eq:centerline}
\end{equation}
With effective body radius $R$ and centreline normal
$\bm n=[-\sin\theta,\cos\theta]^{\mathrm T}$, the two sides
of the robot are
\begin{equation}
\mbox{\small$\displaystyle
\bm P_\Gamma^\pm(s,t)=\bm P_c(s,t)\pm R\bm n(s,t).
$}
\label{eq:shell_interface}
\end{equation}
The sides and end caps form the moving interface $\Gamma(t)$.
Differentiating its position at a fixed material point gives
the surface velocity supplied to the fluid. Tendon actuation produces the bending moment
$\alpha_{\mathrm{drv}}(t)W(s)$, where $W(s)$ is the tendon spacing.
Fluid traction contributes the generalised load $\mathcal Q(s,t)$
conjugate to $\theta$ per unit arc length. Let $\rho_r$, $E$,
and $I(s)$ denote the robot density, Young's modulus, and second
moment of area. With subscripts $s$ and $t$ denoting partial
derivatives, the local bending equation and tip moment condition are
\begin{equation}
\mbox{\small$\displaystyle
\begin{aligned}
\rho_r\big(I\theta_{tt}+J\big)
 &= \big(EI\theta_s-\alpha_{\mathrm{drv}}W\big)_s+\mathcal Q,\\
EI(L)\theta_s(L,t)
 &= \alpha_{\mathrm{drv}}(t)W(L).
\end{aligned}
$}
\label{eq:robot_pde}
\end{equation}
The nonlocal inertia $J$ accounts for the translational acceleration
of the backbone distal to $s$. With cross-sectional area $A(s)$,
it follows directly from the centreline kinematics,
\begin{equation}
\mbox{\small$\displaystyle
J(s,t)=\bm n^{\mathrm T}(s,t)
\int_s^L A(\xi)(\bm P_c)_{tt}(\xi,t)\,\mathrm{d}\xi .
$}
\label{eq:robot_nonlocal_terms}
\end{equation}
For a prescribed tendon-force difference $\Delta_F(t)$,
$\alpha_{\mathrm{drv}}=-\Delta_F/2$. For a prescribed single-sided
tendon displacement $\Delta l(t)$, $\alpha_{\mathrm{drv}}=\lambda/2$,
where $\lambda(t)$ enforces the displacement constraint
$2\Delta l=\int_0^L W\theta_s\,\mathrm{d}s$.
Integrating the displacement constraint by parts and applying
the tip condition gives, for $W(L)\theta(L,t)\ne 0$,
\begin{equation}
\mbox{\small$\displaystyle
\lambda(t)=
\frac{2EI(L)\theta_s(L,t)\theta(L,t)}
     {2\Delta l(t)+\int_0^L W_s(s)\theta(s,t)\,\mathrm{d}s}.
$}
\label{eq:lamber_value_fin}
\end{equation}
We approximate the tangent angle using $N_r$ time-independent
modes $\bm\Phi(s)$ satisfying the base condition
$\bm\Phi(0)=\bm 0$,
\begin{equation}
\mbox{\small$\displaystyle
\theta(s,t)\approx\bm\Phi^{\mathrm T}(s)\bm q_r(t),
\qquad \bm q_r(t)\in\mathbb R^{N_r}.
$}
\label{eq:robot_galerkin_expansion}
\end{equation}
We multiply the local bending equation in~\eqref{eq:robot_pde}
by $\bm\Phi$, integrate over $s\in[0,L]$, and integrate the
moment derivative by parts. The boundary term
$[\bm\Phi(EI\theta_s-\alpha_{\mathrm{drv}}W)]_0^L$ vanishes
because $\bm\Phi(0)=\bm 0$ and the tip moment condition holds.
Substituting the modal expansion~\eqref{eq:robot_galerkin_expansion}
then gives
\begin{equation}
\mbox{\small$\displaystyle
\bm M_r(\bm q_r)_{tt}+\bm C_r+\bm K_r\bm q_r
=\bm u(t)+\bm f_{r,\Gamma},
$}
\label{eq:robot_reduced_dynamics}
\end{equation}
where $\bm u(t)$ is the tendon load and $\bm f_{r,\Gamma}$
is the load exerted by the fluid on the robot, both expressed
in robot modal coordinates:
\begin{equation*}
\mbox{\small$\displaystyle
\bm u(t)=\alpha_{\mathrm{drv}}(t)\int_0^L W\bm\Phi_s\,\mathrm{d}s,
\qquad
\bm f_{r,\Gamma}=\int_0^L\bm\Phi\mathcal Q\,\mathrm{d}s .
$}
\end{equation*}
The constant mass and stiffness matrices are
$\bm M_r=\rho_r\int_0^L I\bm\Phi\bm\Phi^{\mathrm T}\,\mathrm{d}s$
and
$\bm K_r=\int_0^L EI\bm\Phi_s\bm\Phi_s^{\mathrm T}\,\mathrm{d}s$.
The nonlocal inertial term
$\bm C_r=\rho_r\int_0^L\bm\Phi J\,\mathrm{d}s$
depends on $\bm q_r$, $(\bm q_r)_t$, and $(\bm q_r)_{tt}$.

\subsection{Incompressible Fluid Dynamics and Modal Reduction}
\label{subsec:fluid_model}

We model the surrounding water as an incompressible fluid with density $\rho_f$ and dynamic viscosity $\mu$.
We extend the velocity $\bm v_f(\bm x,t)$ and pressure
$p(\bm x,t)$ into the region occupied by the robot so that
the fluid equations can be solved on a fixed Eulerian domain
$\Omega\subset\mathbb R^2$~\cite{griffith2020immersed}.
The Navier--Stokes momentum equation and incompressibility
constraint on $\Omega$ are
\begin{equation}
\mbox{\small$\displaystyle
\begin{aligned}
\rho_f\big[\partial_t\bm v_f+(\bm v_f\cdot\nabla)\bm v_f\big]
  &= -\nabla p+\mu\nabla^2\bm v_f+\bm f_\Gamma,\\
\nabla\cdot\bm v_f &= 0 .
\end{aligned}
$}
\label{eq:fluid_governing}
\end{equation}
Here $\bm f_\Gamma$ is the force per unit volume exerted by
the robot on the fluid. The prescribed outer boundary velocity
and initial velocity field are
\begin{equation}
\mbox{\small$\displaystyle
\bm v_f|_{\partial\Omega}=\bm v_{bc},
\qquad
\bm v_f(\bm x,0)=\bm v_{f,0}(\bm x).
$}
\label{eq:fluid_bc}
\end{equation}
Let $\bm\Phi_{\bm v}(\bm x)$ and $\bm\Phi_p(\bm x)$ collect
the time-independent velocity and pressure modes, with modal
coefficients $\bm q_f(t)\in\mathbb R^{N_v}$ and
$\bm q_p(t)\in\mathbb R^{N_p}$, respectively. For a spatially
uniform, time-independent outer velocity $\bm v_{bc}$, we
expand the fields as
\begin{equation}
\mbox{\small$\displaystyle
\bm v_f\approx\bm v_{bc}+\bm\Phi_{\bm v}^{\mathrm T}\bm q_f,
\qquad
p\approx\bm\Phi_p^{\mathrm T}\bm q_p .
$}
\label{eq:fluid_galerkin_expansion}
\end{equation}
We divide the momentum equation by $\rho_f$, take its dot
product with each velocity mode, and integrate over $\Omega$.
We likewise multiply the incompressibility constraint by each
pressure mode and integrate over $\Omega$. The velocity modes
vanish on $\partial\Omega$, so the expansion satisfies the
prescribed boundary velocity and the boundary term from
integration by parts in the viscous term vanishes. Substituting
\eqref{eq:fluid_galerkin_expansion} yields
\begin{equation}
\mbox{\small$\displaystyle
\begin{aligned}
\bm G_f(\bm q_f)_t+\bm n_f(\bm q_f)+\bm K_\nu\bm q_f
  +\rho_f^{-1}\bm B\bm q_p &= \bm g_\Gamma,\\
\bm D\bm q_f &= \bm 0 ,
\end{aligned}
$}
\label{eq:fluid_reduced_dynamic}
\end{equation}
where $\bm G_f$ and $\bm K_\nu$ are the mass and viscous
matrices, and $\bm B$ and $\bm D$ are the discrete
pressure-gradient and divergence operators, respectively.
The vectors $\bm n_f$ and $\bm g_\Gamma$ are the projections
of $(\bm v_f\cdot\nabla)\bm v_f$ and $\bm f_\Gamma/\rho_f$
onto the velocity modes.  Let $i,j=1,\ldots,N_v$ index velocity modes and
$\ell=1,\ldots,N_p$ index pressure modes. With
$\nu=\mu/\rho_f$, the matrix entries are
\begin{equation}
\mbox{\footnotesize$\displaystyle
\begin{alignedat}{2}
(\bm G_f)_{ij}
 &= \int_\Omega \bm\Phi_{\bm v,i}\cdot\bm\Phi_{\bm v,j}\,\mathrm{d}\Omega,
 &\quad (\bm K_\nu)_{ij}
 &= \nu\int_\Omega \nabla\bm\Phi_{\bm v,i}:
    \nabla\bm\Phi_{\bm v,j}\,\mathrm{d}\Omega,\\
B_{i\ell}
 &= \int_\Omega \bm\Phi_{\bm v,i}\cdot\nabla\Phi_{p,\ell}\,\mathrm{d}\Omega,
 &\quad D_{\ell i}
 &= \int_\Omega \Phi_{p,\ell}\,\nabla\cdot\bm\Phi_{\bm v,i}\,\mathrm{d}\Omega.
\end{alignedat}
$}
\label{eq:fluid_fixed_modal_matrices}
\end{equation}
The entries of $\bm n_f$ and $\bm g_\Gamma$ are
\begin{equation*}
\mbox{\small$\displaystyle
\begin{aligned}
[\bm n_f(\bm q_f)]_i
 &= \int_\Omega \bm\Phi_{\bm v,i}\cdot
    [(\bm v_f\cdot\nabla)\bm v_f]\,\mathrm{d}\Omega,\\
(\bm g_\Gamma)_i
 &= \rho_f^{-1}\int_\Omega
    \bm\Phi_{\bm v,i}\cdot\bm f_\Gamma\,\mathrm{d}\Omega .
\end{aligned}
$}
\end{equation*}
The convective term uses the total velocity reconstructed
from~\eqref{eq:fluid_galerkin_expansion}. The fixed domain
and modes allow the four matrices and the coefficients of
the modal convective term to be precomputed.

\subsection{Residual-Stabilized Explicit Time Integration}
\label{subsec:residual_time_integration}

The robot and fluid modal equations must remain satisfied as
the interface loads evolve. Differentiating these equations
determines the rates of their residuals, but setting the rates
to zero leaves an existing residual unchanged. To limit drift,
we evaluate the residuals of the robot dynamics, fluid momentum, and incompressibility constraint at the current state,
\begin{equation}
\mbox{\small$\displaystyle
\begin{aligned}
\bm e_r
 &= \bm M_r(\bm q_r)_{tt}+\bm C_r+\bm K_r\bm q_r
    -\bm u-\bm f_{r,\Gamma},\\
\bm e_f
 &= (\bm q_f)_t+\bm G_f^{-1}\big(
    \bm n_f+\bm K_\nu\bm q_f
    +\rho_f^{-1}\bm B\bm q_p-\bm g_\Gamma\big),\\
\bm e_{\mathrm{div}}
 &= \bm D\bm q_f .
\end{aligned}
$}
\label{eq:modal_residuals}
\end{equation}
Here $\bm e_f$ is the fluid momentum residual normalised by
$\bm G_f$. For each residual, we prescribe first-order decay
with a constant gain,
\begin{equation}
\mbox{\small$\displaystyle
\dot{\bm e}_i+k_i\bm e_i=\bm 0,
\qquad k_i>0,\quad i\in\{r,f,\mathrm{div}\}.
$}
\label{eq:coupled_residual_stabilizer}
\end{equation}
Dots denote total time derivatives. For the robot, $\bm M_r$ and $\bm K_r$ are constant, while
$\bm C_r$ depends on $\bm q_r$, $(\bm q_r)_t$, and
$(\bm q_r)_{tt}$. Applying the chain rule to $\bm e_r$ and
collecting the terms in $(\bm q_r)_{ttt}$ gives the modal jerk
\begin{equation}
\mbox{\small$\displaystyle
\begin{aligned}
(\bm q_r)_{ttt}
={}&\left(\bm M_r+
       \frac{\partial\bm C_r}{\partial(\bm q_r)_{tt}}\right)^{-1}
 \Bigg[
 \dot{\bm u}+\dot{\bm f}_{r,\Gamma}-k_r\bm e_r\\
&-\left(\frac{\partial\bm C_r}{\partial\bm q_r}
        +\bm K_r\right)(\bm q_r)_t
 -\frac{\partial\bm C_r}{\partial(\bm q_r)_t}(\bm q_r)_{tt}
 \Bigg],
\end{aligned}
$}
\label{eq:robot_analytical_modal_jerk}
\end{equation}
assuming the effective modal inertia is nonsingular. For the fluid, differentiating $\bm e_f$ introduces both the
pressure rate $(\bm q_p)_t$ and the second time derivative
$(\bm q_f)_{tt}$ of the velocity coefficients. The momentum
stabilization law relates them through
\begin{equation}
\mbox{\small$\displaystyle
\begin{aligned}
(\bm q_f)_{tt}
={}&\bm G_f^{-1}\Big[
 \dot{\bm g}_\Gamma-\dot{\bm n}_f-\bm K_\nu(\bm q_f)_t
 -\rho_f^{-1}\bm B(\bm q_p)_t\Big]
 -k_f\bm e_f ,
\end{aligned}
$}
\label{eq:fluid_analytical_modal_acceleration}
\end{equation}
Here $\dot{\bm n}_f=(\partial\bm n_f/\partial\bm q_f)(\bm q_f)_t$.
With initial data satisfying the divergence component
of~\eqref{eq:coupled_residual_stabilizer}, one further time
derivative gives
$\bm D(\bm q_f)_{tt}=-k_{\mathrm{div}}\dot{\bm e}_{\mathrm{div}}$.
Substituting~\eqref{eq:fluid_analytical_modal_acceleration}
and solving for the pressure rate yields
\begin{equation}
\mbox{\small$\displaystyle
\begin{aligned}
(\bm q_p)_t
={}&\rho_f(\bm D\bm G_f^{-1}\bm B)^{-1}
\Big[
\bm D\bm G_f^{-1}
\big(\dot{\bm g}_\Gamma-\dot{\bm n}_f-\bm K_\nu(\bm q_f)_t\big)\\
&\qquad -k_f\bm D\bm e_f
+k_{\mathrm{div}}\dot{\bm e}_{\mathrm{div}}
\Big].
\end{aligned}
$}
\label{eq:fluid_pressure_derivative_solution}
\end{equation}
With the pressure reference fixed, we assume that
$\bm D\bm G_f^{-1}\bm B$ is nonsingular on the retained
pressure modes. Given the current load rates, we evaluate
$(\bm q_p)_t$ from~\eqref{eq:fluid_pressure_derivative_solution}
and substitute it into~\eqref{eq:fluid_analytical_modal_acceleration}
to obtain $(\bm q_f)_{tt}$. Together with the robot modal jerk
in~\eqref{eq:robot_analytical_modal_jerk}, these expressions
provide the derivatives required for explicit time integration
of the robot state $(\bm q_r,(\bm q_r)_t,(\bm q_r)_{tt})$
and the fluid state $(\bm q_f,(\bm q_f)_t,\bm q_p)$.

\subsection{Two-Way Coupling at the Moving Interface}
\label{subsec:coupling}

The two coupling quantities are the fluid modal forcing
$\bm g_\Gamma$ and the robot modal load $\bm f_{r,\Gamma}$.
Their current values enter the residuals
in~\eqref{eq:modal_residuals}. Their time derivatives supply
the load rates required for explicit integration.

\begin{itemize}
\item \textbf{Robot motion to fluid forcing.}
The robot kinematics in~\eqref{eq:centerline}
and~\eqref{eq:shell_interface} determine the surface velocity.
At each material point on the moving interface, the no-slip
condition requires
\begin{equation}
\mbox{\small$\displaystyle
\bm v_f(\bm P_\Gamma,t)=(\bm P_\Gamma)_t,
\qquad \bm P_\Gamma\in\Gamma(t).
$}
\label{eq:interface_kinematics}
\end{equation}
Projecting the force density exerted by the robot on the fluid
onto the velocity modes gives
\begin{equation}
\mbox{\small$\displaystyle
\bm g_\Gamma(t)=\rho_f^{-1}\int_\Omega
\bm\Phi_{\bm v}(\bm x)\,\bm f_\Gamma(\bm x,t)\,\mathrm d\Omega ,
$}
\label{eq:fluid_modal_load_from_traction}
\end{equation}
where the force density consists of the surface direct forcing
and the interior penalty,
\begin{equation*}
\mbox{\small$\displaystyle
\begin{aligned}
\bm f_\Gamma(\bm x,t)
={}&\frac{\rho_f}{\Delta t_\tau}
 \int_{\Gamma(t)}\delta(\bm x-\bm P_\Gamma)
 \big[(\bm P_\Gamma)_t-\bm v_f(\bm P_\Gamma,t)\big]
 \,\mathrm dA\\
&+\alpha_{\mathrm{int}}\chi_r(\bm x,t)
 \big[\bm v_r(\bm x,t)-\bm v_f(\bm x,t)\big].
\end{aligned}
$}
\end{equation*}
Dividing the surface velocity mismatch before correction by
the correction interval $\Delta t_\tau$ gives the direct-forcing
acceleration~\cite{uhlmann2005directforcing}. The two-dimensional
Dirac distribution $\delta$ locates each contribution at its
surface point, and $\mathrm dA$ gives its planar quadrature
weight. The interior penalty, scaled by the coefficient
$\alpha_{\mathrm{int}}$ and body indicator $\chi_r$, drives the
extended fluid velocity toward the local robot velocity $\bm v_r$. The modal forcing $\bm g_\Gamma$ enters the fluid momentum
residual $\bm e_f$, and its total time derivative
$\dot{\bm g}_\Gamma$ accounts for both forcing terms as the
interface moves. We use $\dot{\bm g}_\Gamma$ to obtain the
pressure rate $(\bm q_p)_t$
from~\eqref{eq:fluid_pressure_derivative_solution}, then
substitute both rates into~\eqref{eq:fluid_analytical_modal_acceleration}
to obtain $(\bm q_f)_{tt}$.
\item \textbf{Fluid stress to robot loading.}
Projecting the generalised fluid load onto the bending modes
gives the robot modal load
\begin{equation}
\mbox{\small$\displaystyle
\bm f_{r,\Gamma}(t)
=\int_0^L\bm\Phi(s)\,\mathcal Q(s,t)\,\mathrm ds ,
$}
\label{eq:robot_force_from_traction}
\end{equation}
where $\mathcal Q(s,t)$ is the resultant fluid force distal
to $s$ projected onto the backbone normal $\bm n(s,t)$,
\begin{equation}
\mbox{\small$\displaystyle
\begin{aligned}
\mathcal Q(s,t)
={}&\int_s^L q_t(\xi,t)
 \sin\!\big[\theta(\xi,t)-\theta(s,t)\big]\,\mathrm d\xi\\
 &+\int_s^L q_n(\xi,t)
 \cos\!\big[\theta(\xi,t)-\theta(s,t)\big]\,\mathrm d\xi .
\end{aligned}
$}
\label{eq:fluid_load_components}
\end{equation}
Here $q_t$ and $q_n$ are the tangential and normal fluid
forces per unit backbone length at $\xi$. By~\eqref{eq:centerline},
a variation of $\theta$ at $s$ displaces the distal centreline
along $\bm n(s,t)$. Projecting the tangent and normal at $\xi$
onto this direction gives the sine and cosine factors,
respectively. At each backbone position $\xi$, the tangential and normal
line loads are obtained by resolving the fluid forces on the
two wetted sides in the local backbone frame,
\begin{equation}
\mbox{\small$\displaystyle
\begin{bmatrix}q_t(\xi,t)\\ q_n(\xi,t)\end{bmatrix}
=
\begin{bmatrix}
 \cos\theta & \sin\theta\\
-\sin\theta & \cos\theta
\end{bmatrix}_{\!(\xi,t)}
\sum_{\pm}
 \bm\tau_\Gamma(\bm P_\Gamma^\pm,t)
 \frac{\mathrm dS^\pm}{\mathrm d\xi} ,
$}
\label{eq:traction_to_line_force}
\end{equation}
where $\mathrm dS^\pm/\mathrm d\xi$ is the wetted area per
unit backbone arc length on each side. The outward normals
at $\bm P_\Gamma^\pm$ are $\pm\bm n$, so the fluid-side
stress gives
\begin{equation}
\mbox{\small$\displaystyle
\bm\tau_\Gamma(\bm P_\Gamma^\pm,t)
=\pm\left[-p\bm I+\mu\big(\nabla\bm v_f+
  (\nabla\bm v_f)^{\mathrm T}\big)\right]_{\bm P_\Gamma^\pm}
  \bm n(s,t).
$}
\label{eq:fluid_surface_traction}
\end{equation}
On a wetted end cap, the same stress tensor acts on the local
outward normal. The modal load $\bm f_{r,\Gamma}$ enters the
robot residual $\bm e_r$. When differentiating the traction
along the moving surface, we use the pressure rate
from~\eqref{eq:fluid_pressure_derivative_solution}.
The resulting load rate enters~\eqref{eq:robot_analytical_modal_jerk}
to give the robot modal jerk.

\end{itemize}

\section{Numerical Evaluation and Experimental Validation}
\label{sec:numerical_validation}

We evaluate the proposed model of two-way fluid--structure
interaction between the continuum robot and the surrounding
fluid. We first assess computational cost and residuals in
simulation across three cases covering tendon-driven motion
and passive deformation under imposed flow. For the two
tendon-actuated cases, we then validate the coupled predictions
of the robot centreline and surrounding velocity field against
water-tank measurements.

\subsection{Test Cases and Comparison Methods}
\label{subsec:evaluation_cases}

The simulations use the robot parameters in
Table~\ref{tab:robot_parameters} and a planar fluid domain
matching the $0.8~\mathrm{m}\times0.8~\mathrm{m}$ footprint
of the water tank. The water density and dynamic viscosity are
$\rho_f=1000~\mathrm{kg\,m^{-3}}$ and
$\mu=1.0\times10^{-3}~\mathrm{Pa\,s}$, respectively.
Each simulation spans $4.0~\mathrm{s}$.
 \begin{table}[t]
    \scriptsize
    \centering
    \caption{Physical parameters of the robot.}
    \label{tab:robot_parameters}
    \renewcommand{\arraystretch}{1.15}
    \begin{tabular}{@{}lccc@{}}
        \toprule
        Parameter & Symbol & Value & Unit \\
        \midrule
        Effective length       & $L$ & $0.40$              & $\mathrm{m}$ \\
        Young's modulus        & $E$ & $6.0\times10^{10}$  & $\mathrm{Pa}$ \\
        Second moment of area  & $I$ & $3.125\times10^{-13}$ & $\mathrm{m^4}$ \\
        Cross-sectional area   & $A$ & $1.50\times10^{-5}$ & $\mathrm{m^2}$ \\
        Effective radius       & $R$ & $5.0\times10^{-4}$  & $\mathrm{m}$ \\
        Density                & $\rho_r$ & $1600$         & $\mathrm{kg\,m^{-3}}$ \\
        Viscous damping        & $c_{\mathrm{damp}}$ & $2.0$
                               & $\mathrm{N\,m\,s\,rad^{-1}}$ \\
        Tendon spacing         & $W$ & $1.60\times10^{-2}$ & $\mathrm{m}$ \\
        \bottomrule
    \end{tabular}%
\end{table}  
The first two cases prescribe the same final tendon-displacement
difference over different rise times. The third case examines
passive deformation under an imposed flow.
\begin{itemize}
    \item \textbf{Case I. Slow ramp input.}
    The tendon-displacement difference increases linearly from
    zero to $35~\mathrm{mm}$ over $4.0~\mathrm{s}$.

    \item \textbf{Case II. Rapid step input.}
    The tendon-displacement difference reaches $35~\mathrm{mm}$
    within $0.5~\mathrm{s}$ and remains constant for the remainder of the 4.0~s trial.

    \item \textbf{Case III. Imposed background flow.}
    A uniform flow of $0.02~\mathrm{m\,s^{-1}}$ acts on the
    robot without tendon actuation.
\end{itemize}
We compare three methods for predicting robot deformation and
the surrounding flow. All three use explicit Euler time integration.
\begin{itemize}
    \item \textbf{Modal discretization with residual stabilization
    (MD--RS, proposed).} MD--RS advances the coupled robot and fluid modal equations using the residual stabilization.
    \item \textbf{Spatial discretization with explicit Euler
    time integration (SD--EE).}
    This baseline solves the coupled robot and fluid equations using conventional spatial discretization, reflecting standard practice in FSI simulations~\cite{hou2012numerical}.
    \item \textbf{BDA model with fluid spatial discretization
    and explicit Euler time integration (BDA+FSD--EE).}
    The BDA model~\cite{renda2014dynamic} is widely used to predict the motion of underwater TDCRs but does not resolve the surrounding flow. We then employ the predicted motion to compute the surrounding velocity field using the same fluid spatial discretization (FSD) as in SD--EE.
\end{itemize}
Across three cases, we evaluate computational cost, numerical accuracy in satisfying the governing equations, and numerical stability. For Cases I and II, we also compare the predicted robot centrelines and flow-velocity fields with water-tank measurements.
\begin{table}[t]
    \centering
    \caption{Main-loop runtime for a $4.0~\mathrm{s}$ simulation.}
    \label{tab:runtime_accuracy}
    \renewcommand{\arraystretch}{1.15}
    \resizebox{\columnwidth}{!}{%
        \begin{tabular}{@{}lccc@{}}
            \toprule
            & \multicolumn{3}{c}{Total time in s (mean ms per fluid update)} \\
            \cmidrule(l){2-4}
            Method & Case I & Case II & Case III \\
            \midrule
            \textbf{MD--RS} & 3.554 (4.44) & 3.410 (4.26) & 3.711 (4.64) \\
            SD--EE          & 6.985 (8.73) & 6.506 (8.13) & 6.275 (7.84) \\
            BDA+FSD--EE     & 2.387 (2.98) & 2.311 (2.89) & 2.158 (2.70) \\
            \midrule
            Speedup (SD--EE / MD--RS)
                & $1.97\times$ & $1.91\times$ & $1.69\times$ \\
            \bottomrule
        \end{tabular}%
    }
\end{table}
\subsection{Numerical Evaluation}
\label{subsec:numerical_evaluation}

All simulations were run on an Intel Core i7-12700F processor.
MD--RS represents the robot tangent angle
in~\eqref{eq:robot_galerkin_expansion} using $N_r=6$ bending modes.
The fluid expansion in~\eqref{eq:fluid_galerkin_expansion} employs
$N_v=20\times20$ velocity modes and $N_p=20\times20$ pressure modes.
For the computational cost comparison, SD--EE and BDA+FSD--EE
use the same spatial fluid grid, with $N_x=20$ and $N_y=20$ in
the $x$- and $y$-directions, respectively. For the robot in
SD--EE, we use $N_r^{\mathrm{SD}}=12$, the coarsest spatial
discretization sufficient to capture the robot dynamics~\cite{11685325}. For all three methods, the default fluid and robot time steps were
$h_f=5~\mathrm{ms}$ and $h_r=0.8~\mathrm{ms}$, respectively.
At these settings, each $4.0~\mathrm{s}$ simulation comprised
800 fluid updates.

\subsubsection{Computational Cost}

MD--RS achieved speedups of $1.97\times$, $1.91\times$, and
$1.69\times$ over SD--EE in Cases~I, II, and~III, respectively
(Table~\ref{tab:runtime_accuracy}). Both methods resolve two-way
fluid--structure coupling at the same time steps. Using precomputed
modal operators, MD--RS required $4.26$--$4.64~\mathrm{ms}$ per
fluid update on average, compared with $7.84$--$8.73~\mathrm{ms}$
for SD--EE. The MD--RS main loop thus kept pace with the
$5~\mathrm{ms}$ fluid time step on average in all three cases. BDA+FSD--EE has the lowest mean cost per update
($2.70$--$2.98~\mathrm{ms}$). Its BDA model supplies the
hydrodynamic loads directly, so the robot can be advanced
without computing the traction exerted by the reconstructed flow.

\begin{table}[t]
    \centering
    \caption{Maximum flow divergence and normalized robot-dynamics and
    fluid-momentum residuals.}
    \label{tab:test_Stabilizer}
    \scriptsize
    \setlength{\tabcolsep}{2pt}
    \renewcommand{\arraystretch}{1.15}
    \begin{tabular*}{\columnwidth}{@{\extracolsep{\fill}}llccc@{}}
        \toprule
        Case & Method & $\bm e_{\mathrm{div}}$ & $R_r$ & $R_f$ \\
             &        & {\tiny Max. divergence ($\mathrm{s}^{-1}$)}
                      & \multicolumn{2}{c@{}}{\tiny
                        $R_j=\max_t\operatorname{RMS}(\bm e_j(t))/S_j,\;
                        j\in\{r,f\}$} \\
        \midrule
        I   & \textbf{MD--RS} & $2.12\times10^{-16}$ & $2.08\times10^{-15}$ & $5.67\times10^{-17}$ \\
            & MD--EE          & $0.31$  & $1.19$ & $2.11$ \\
            & SD--EE          & $0.02$  & $0.05$ & $0.28$ \\
            & BDA+FSD--EE     & $3.268$ & $2.27\times10^{-3}$ & $0.25$ \\
        \midrule
        II  & \textbf{MD--RS} & $3.47\times10^{-16}$ & $4.10\times10^{-15}$ & $5.26\times10^{-17}$ \\
            & MD--EE          & $3.81$ & $0.83$ & $1.10$ \\
            & SD--EE          & $0.08$ & $4.45\times10^{-3}$ & $0.29$ \\
            & BDA+FSD--EE     & $6.05$ & $4.26\times10^{-3}$ & $0.31$ \\
        \midrule
        III & \textbf{MD--RS} & $1.64\times10^{-17}$ & $2.15\times10^{-15}$ & $6.25\times10^{-17}$ \\
            & MD--EE          & $0.02$ & $0.05$ & $1.08$ \\
            & SD--EE          & $0.02$ & $4.58\times10^{-3}$ & $0.44$ \\
            & BDA+FSD--EE     & $0.03$ & $1.74\times10^{-3}$ & $0.47$ \\
        \bottomrule
    \end{tabular*}\par
    \vspace{6pt}
    {\raggedright
    \addtolength{\baselineskip}{1pt}
    $S_r$ and $S_f$ are the robot and fluid reference scales ~\cite{min2007underrelaxation,li2015improved,hicks2015model}, respectively,
    and are held fixed across ablations of the same method and
    case.\par}
\end{table}

\subsubsection{Baseline Comparison and Stabilization Ablation}

Eq.~\eqref{eq:modal_residuals} defines the modal residuals
$\bm e_r$ for robot dynamics, $\bm e_f$ for fluid momentum, and
$\bm e_{\mathrm{div}}$ for incompressibility.
Table~\ref{tab:test_Stabilizer} reports maximum flow divergence
as the incompressibility metric and normalized residual magnitudes
for the robot dynamics and fluid momentum. For SD--EE
and BDA+FSD--EE, we evaluate the corresponding residuals using
each method's discrete equations. MD--RS yields the lowest values of all three metrics in every
case. Across Cases~I--III, the normalized
fluid-momentum residual is at most $6.25\times10^{-17}$ for
MD--RS, compared with $0.28$--$0.44$ for SD--EE and
$0.25$--$0.47$ for BDA+FSD--EE. All three metrics for MD--RS
remain near round-off level, indicating that the computed robot
motion and flow simultaneously satisfy the discrete robot
dynamics, fluid momentum, and incompressibility constraint
to this precision. To isolate the effect of residual stabilization, we compare MD–RS with its unstabilized variant, MD–EE, using the same modal bases and explicit Euler time steps. Under the rapid step (Case~II), enabling stabilization reduces the maximum divergence from $3.81$ to $3.47\times10^{-16}~\mathrm{s}^{-1}$. Under the slow ramp (Case~I), it reduces the normalized magnitude of $\bm e_r$ from $1.19$ to $2.08\times10^{-15}$ and that of $\bm e_f$ from $2.11$ to $5.67\times10^{-17}$.

\subsubsection{Sensitivity to the Fluid Time Step}

\begin{figure}[t]
    \centering
    \includegraphics[width=0.92\linewidth]{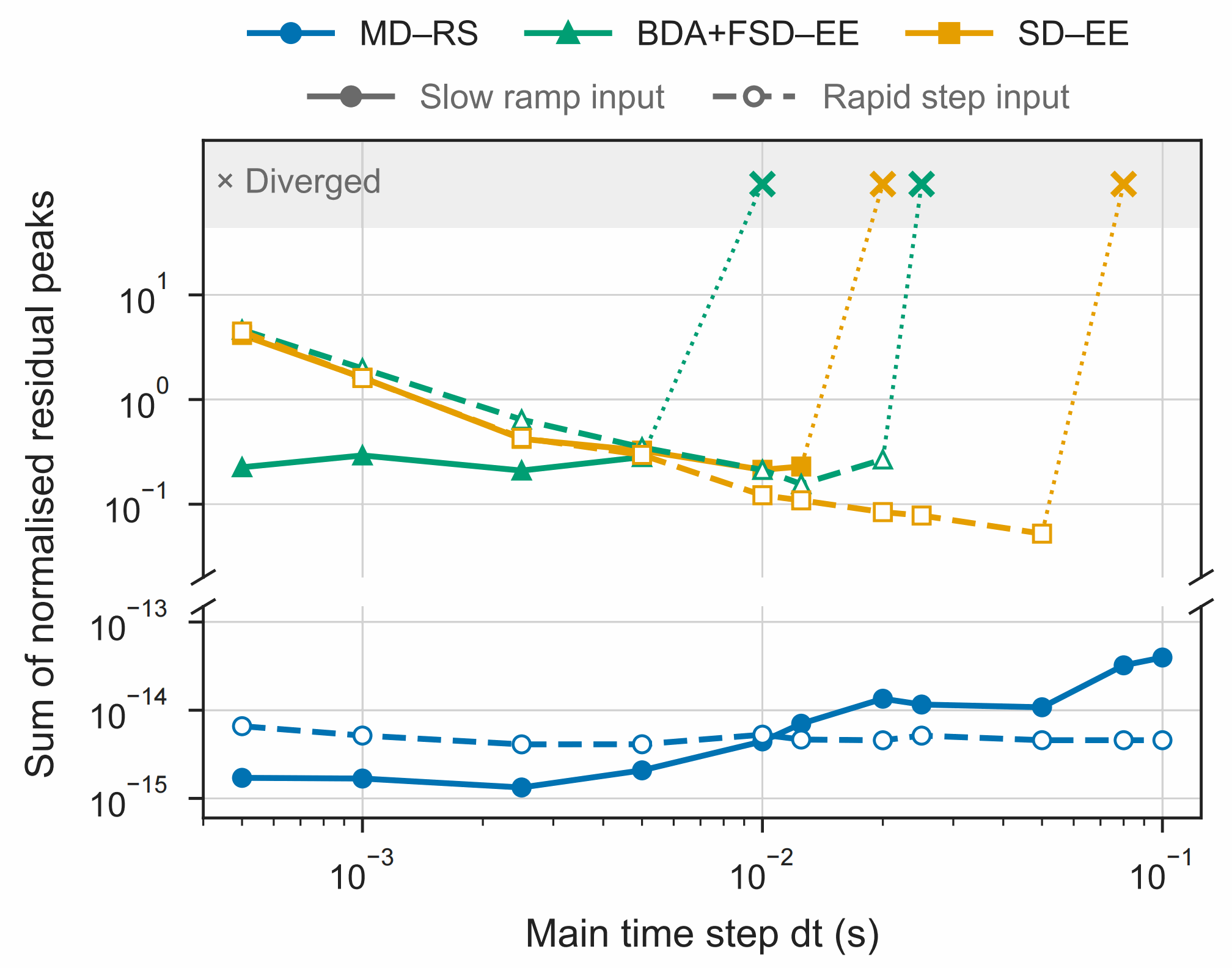}
    \caption{Fluid time-step sensitivity test.}
    \label{fig:residual_error}
\end{figure}

For the slow ramp (Case~I) and rapid step (Case~II), we vary the fluid time step $h_f$ from $0.5$ to $100~\mathrm{ms}$ while keeping the normalization scales fixed. For each completed run, we take the maximum over time of each of the three normalized residuals in~Table. \ref{tab:test_Stabilizer}. Fig. ~\ref{fig:residual_error} shows the sum of these three maxima. MD--RS completes every run for both inputs. The sum remains below $10^{-13}$ throughout the sweep, including at $h_f=100~\mathrm{ms}$, twenty times the default fluid time step. These small residuals indicate that the computed solutions closely satisfy the discrete equations for robot dynamics and fluid momentum, as well as the incompressibility constraint. Under the slow ramp, the first tested time step at which a run diverges is $10~\mathrm{ms}$ for BDA+FSD--EE and $20~\mathrm{ms}$ for SD--EE. Under the rapid step, the corresponding values are $25$ and $80~\mathrm{ms}$.

\begin{figure}[t]
    \centering
    \includegraphics[width=0.92\linewidth]{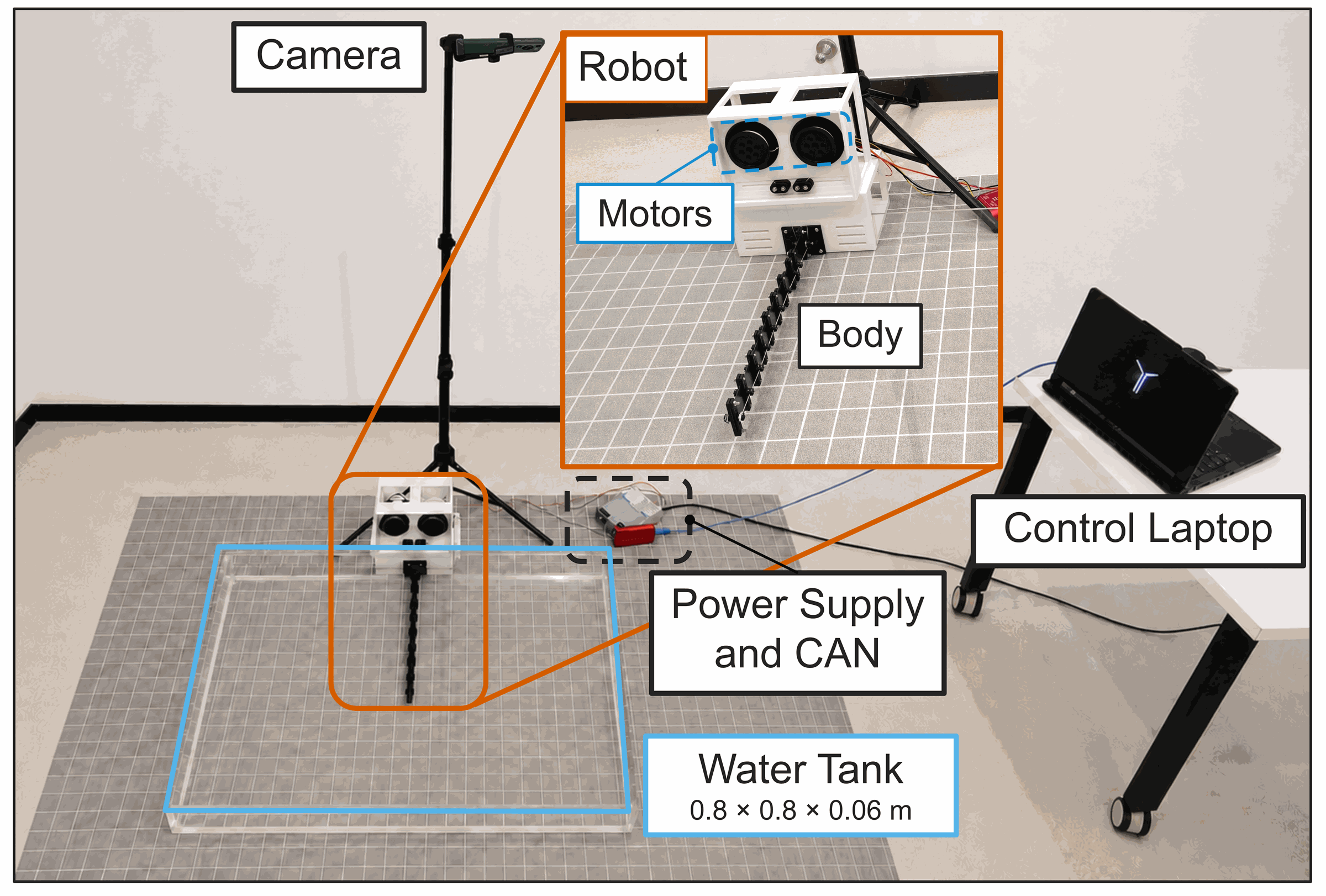}
    \caption{Experimental water-tank setup.}
    \label{fig:experiment_setup}
\end{figure}
\subsection{Experimental Validation}
\label{subsec:experimental_validation}

Under the slow ramp and rapid step, we compare the robot centrelines and planar velocity fields predicted by MD–RS, SD–EE, and BDA+FSD–EE with water-tank measurements.
\begin{figure*}[t]
    \centering
    \includegraphics[width=\linewidth]{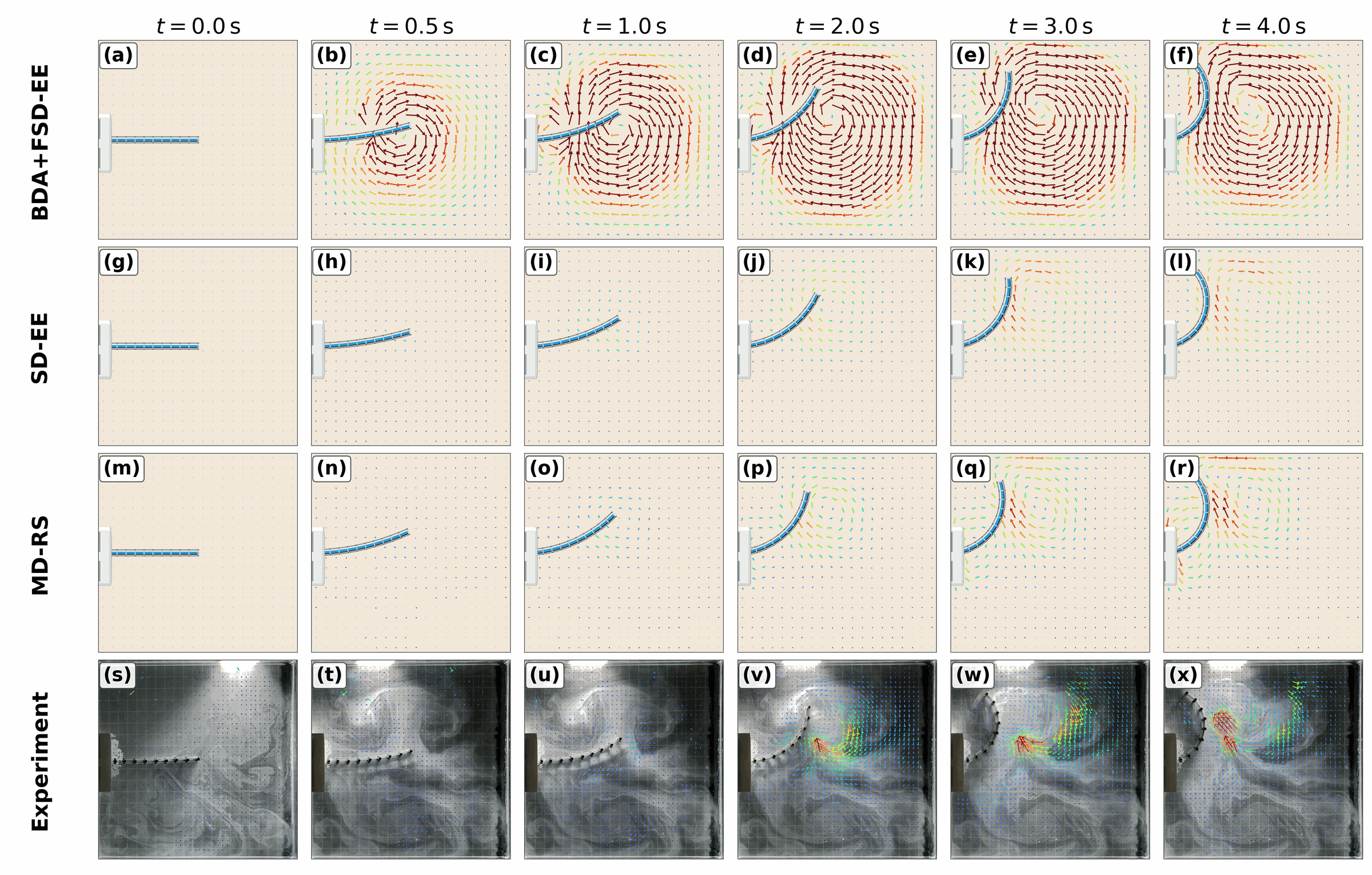}
    \caption{Robot deformation and planar fluid velocity under
    the slow ramp (Case~I).}
    \label{fig:sim_case_linear}
\end{figure*}

\begin{figure*}[t]
    \centering
    \includegraphics[width=\linewidth]{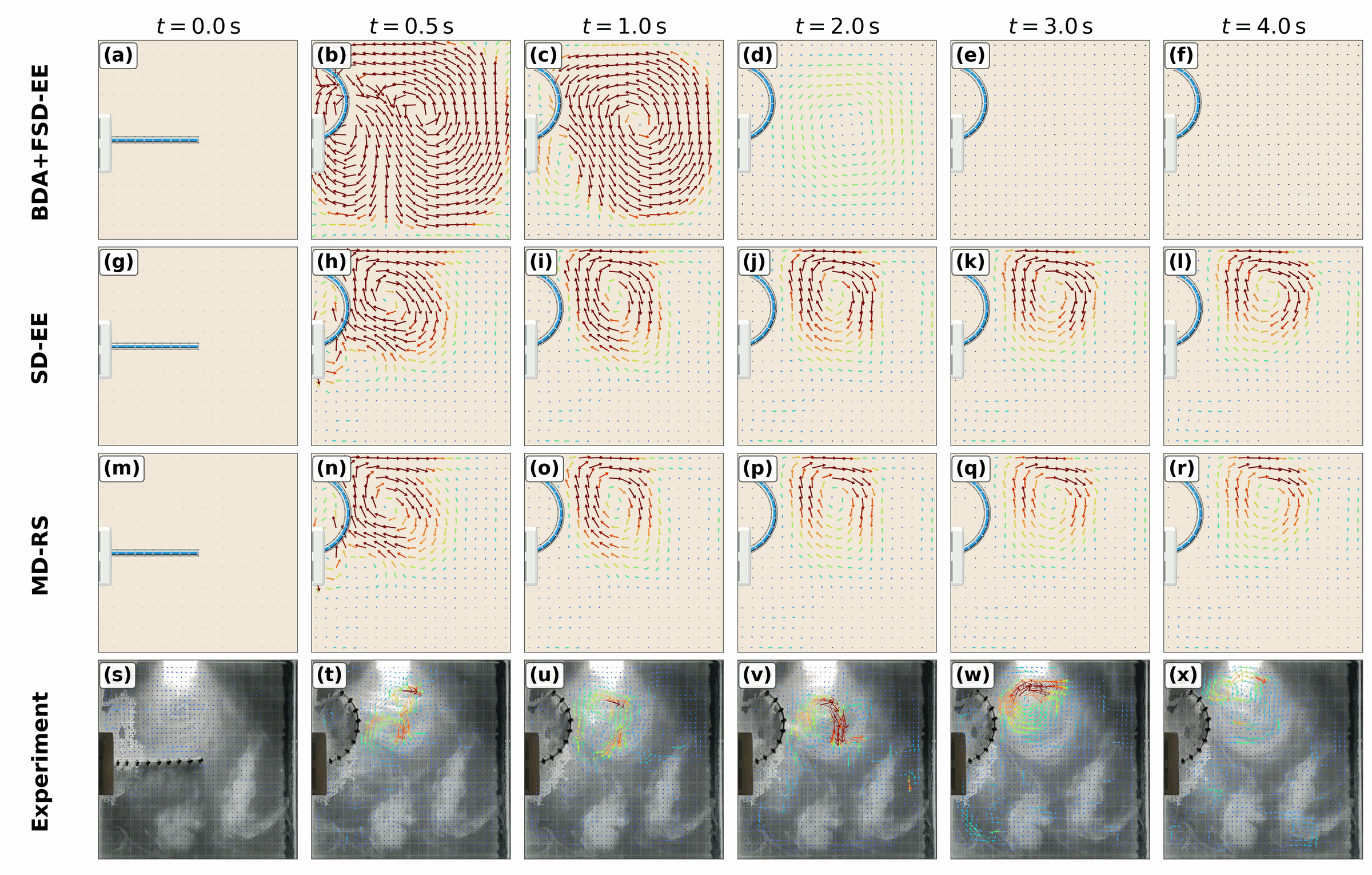}
    \caption{Robot deformation and planar fluid velocity under
    the rapid step (Case~II).}
    \label{fig:sim_case_step}
\end{figure*}

\subsubsection{Experimental Water-Tank Setup}

DC motors drive the tendons, and a control computer logs data over the CAN bus (Fig.~\ref{fig:experiment_setup}). A camera records the robot and the surrounding tracer particles. Side-mounted LEDs illuminate the $15~\mu\mathrm{m}$ hollow glass beads in a darkened room. From the same recordings, we extract the robot centreline and estimate the planar fluid velocity field using particle image velocimetry (PIV) measurement~\cite{westerweel2013piv}.

\subsubsection{Error Metrics}

Table~\ref{tab:sim_real_velocity_centerline} reports normalized
root-mean-square errors (NRMSEs). We interpolate each predicted
velocity field onto the PIV grid and average it over each frame-pair
interval. At each valid sample $(i,k)$ shared by all three methods,
$\delta\bm v_{i,k}$ is the resulting velocity minus the PIV velocity
$\bm v^{\mathrm{PIV}}_{i,k}$. The measured RMS speeds are $9.7483$
and $15.7497~\mathrm{mm\,s^{-1}}$ in Cases~I and~II, respectively. For each of the $N_t$ time-aligned frames, $\delta\bm p_{j,k}$ is the difference between predicted and measured base-relative centreline positions at point $j$. We use $101$ equally spaced points along normalized arc length, with trapezoidal weights $w_j$, and normalize the error by the robot length $L=0.40~\mathrm{m}$.

\begin{table}[t]
    \centering
    \caption{Prediction errors against measurements.}
    \label{tab:sim_real_velocity_centerline}
    \scriptsize
    \setlength{\tabcolsep}{2pt}
    \renewcommand{\arraystretch}{1.15}
    \begin{tabular*}{\columnwidth}{@{}l@{\extracolsep{\fill}}lcc@{}}
        \toprule
        & & \multicolumn{2}{c}{NRMSE} \\
        \cmidrule(l){3-4}
        Case & Method & Velocity vector & Centreline \\
             &        & {\tiny $\displaystyle
                         100\%\sqrt{\frac{\sum_{i,k}\|\delta\bm v_{i,k}\|_2^2}
                                    {\sum_{i,k}\|\bm v^{\mathrm{PIV}}_{i,k}\|_2^2}}$}
                      & {\tiny $\displaystyle
                         \frac{100\%}{L}\sqrt{\frac{1}{N_t}
                         \sum\nolimits_{j,k}w_j\|\delta\bm p_{j,k}\|_2^2}$} \\
        \midrule
        I  & \textbf{MD--RS} & \textbf{24.09\%}  & \textbf{7.13\%} \\
           & SD--EE          & 26.60\% (9.4\%)   & 7.20\% (1.0\%) \\
           & BDA+FSD--EE     & 159.48\% (84.9\%) & 7.25\% (1.7\%) \\
        \midrule
        II & \textbf{MD--RS} & \textbf{41.37\%}  & \textbf{6.33\%} \\
           & SD--EE          & 48.54\% (14.8\%)  & 6.97\% (9.2\%) \\
           & BDA+FSD--EE     & 175.81\% (76.5\%) & 8.01\% (21.0\%) \\
        \bottomrule
    \end{tabular*}\par
    \vspace{7pt}
    {\raggedright
    \addtolength{\baselineskip}{1pt}
    Parentheses give the percentage reduction in NRMSE from each
    baseline to MD--RS.\par}
\end{table}

\subsubsection{Experimental Results}

Under the slow ramp (Case~I), MD--RS reduces velocity-vector NRMSE
by $9.4\%$ relative to SD--EE and $84.9\%$ relative to BDA+FSD--EE
(Table~\ref{tab:sim_real_velocity_centerline}). The corresponding
reductions in centreline NRMSE are smaller, at $1.0\%$ and $1.7\%$.
At $t=0.5~\mathrm{s}$, MD--RS and SD--EE both reproduce the weak
flow observed by PIV. BDA+FSD--EE already predicts broad circulation
around the robot (Fig.~\ref{fig:sim_case_linear}). Under the rapid step (Case~II), MD--RS reduces velocity-vector and
centreline NRMSE by $14.8\%$ and $9.2\%$, respectively, relative
to SD--EE. Relative to BDA+FSD--EE, the reductions are $76.5\%$
and $21.0\%$. At $t=3.0~\mathrm{s}$, after the tendon displacement
reaches its final value, PIV still shows circulation near the robot.
Both coupled models capture this persistence, while BDA+FSD--EE
predicts little remaining flow (Fig.~\ref{fig:sim_case_step}). From Case~I to Case~II, the velocity-vector NRMSE of MD--RS
increases from $24.09\%$ to $41.37\%$, while its centreline NRMSE
decreases from $7.13\%$ to $6.33\%$. The planar model omits flow
above and below the robot, which may affect the in-plane velocities
and hydrodynamic loads. Uncertainty in estimating tracer displacements
from PIV images and in locating the robot centreline may also
contribute to the observed errors.

\section{Conclusions}
\label{sec:conclusions}
\vspace{-0.5mm}
We present a Newtonian FSI framework that couples the dynamics of an underwater tendon-driven continuum robot with the incompressible Navier–Stokes equations. The proposed method uses Galerkin projection to reduce both systems and first-order residual stabilization to limit drift in the coupled dynamics and the discrete incompressibility constraint. At matched time steps, MD--RS runs
$1.69$--$1.97$ times as fast as SD--EE. In water-tank tests, MD--RS
yields the lowest centreline errors and reduces velocity-vector NRMSE
by $9.4\%$--$14.8\%$ relative to SD--EE and $76.5\%$--$84.9\%$
relative to BDA+FSD--EE. The proposed method thus runs faster than
SD--EE and more closely reproduces both the measured robot deformation
and the surrounding flow. Future work will extend the formulation to
three-dimensional flow and out-of-plane robot deformation.

\bibliographystyle{IEEEtran}
\bibliography{reference}

@article{paifelman2024fluid,
  author  = {Paifelman, Elena and Riccardi, Giorgio and Ciappi, Elena},
  title   = {Fluid-structure coupled analytical model for oscillatory
             fish-like propulsion},
  journal = {Ocean Engineering},
  volume  = {299},
  pages   = {117292},
  year    = {2024},
  doi     = {10.1016/j.oceaneng.2024.117292}
}

@article{jaiman2011combined,
  author  = {Jaiman, R. and Geubelle, P. and Loth, E. and Jiao, X.},
  title   = {Combined interface boundary condition method for
             unsteady fluid--structure interaction},
  journal = {Computer Methods in Applied Mechanics and Engineering},
  volume  = {200},
  number  = {1--4},
  pages   = {27--39},
  year    = {2011},
  doi     = {10.1016/j.cma.2010.06.039}
}

@article{matthies2006algorithms,
  author  = {Matthies, Hermann G. and Niekamp, Rainer and Steindorf, Jan},
  title   = {Algorithms for strong coupling procedures},
  journal = {Computer Methods in Applied Mechanics and Engineering},
  volume  = {195},
  number  = {17--18},
  pages   = {2028--2049},
  year    = {2006},
  doi     = {10.1016/j.cma.2004.11.032}
}

@article{li2023underwaterspectral,
  title={An Underwater Near-Infrared Spectral Continuum Robot as a Tool for In Situ Detection and Classification},
  author={Li, Yunfei and Shen, Fuzhou and Lang, Ziyue and Cai, Maojian and Zeng, Qingyi and Liu, Qian and Cai, Fuhong},
  journal={Measurement},
  volume={216},
  pages={112913},
  year={2023},
  doi={10.1016/j.measurement.2023.112913}
}

@inproceedings{sourkounis2024deepsea,
  title={Tendon-Driven Continuum Robot for Deep-Sea Application},
  author={Sourkounis, Cora Maria and Kwasnitschka, Tom and Raatz, Annika},
  booktitle={2024 IEEE International Conference on Robotics and Automation (ICRA)},
  pages={1498--1504},
  year={2024},
  doi={10.1109/ICRA57147.2024.10611177}
}

@article{sitler2025continuumuvms,
  title={Design, Kinematics, and Deployment of a Continuum Underwater Vehicle-Manipulator System},
  author={Sitler, Justin and Wang, Long},
  journal={Journal of Mechanisms and Robotics},
  volume={17},
  number={5},
  pages={051001},
  year={2025},
  doi={10.1115/1.4066554}
}

@article{stabile2018finitevolume,
  title={Finite Volume {POD--Galerkin} Stabilised Reduced Order Methods for the Parametrised Incompressible {Navier--Stokes} Equations},
  author={Stabile, Giovanni and Rozza, Gianluigi},
  journal={Computers \& Fluids},
  volume={173},
  pages={273--284},
  year={2018},
  doi={10.1016/j.compfluid.2018.01.035}
}

@article{webster2010design,
  title={Design and kinematic modeling of constant curvature continuum robots: A review},
  author={Webster III, Robert J and Jones, Bryan A},
  journal={The International Journal of Robotics Research},
  volume={29},
  number={13},
  pages={1661--1683},
  year={2010},
  publisher={SAGE Publications, Sage UK: London, England}
}

@article{renda2014dynamic,
  title={Dynamic Model of a Multibending Soft Robot Arm Driven by Cables},
  author={Renda, Federico and Giorelli, Michele and Calisti, Marcello and Cianchetti, Matteo and Laschi, Cecilia},
  journal={IEEE Transactions on Robotics},
  volume={30},
  number={5},
  pages={1109--1122},
  year={2014},
  doi={10.1109/TRO.2014.2325992}
}

@article{boyer2021dynamics,
  title={Dynamics of Continuum and Soft Robots: A Strain Parameterization Based Approach},
  author={Boyer, Fr{\'e}d{\'e}ric and Lebastard, Vincent and Candelier, Fabien and Renda, Federico},
  journal={IEEE Transactions on Robotics},
  volume={37},
  number={3},
  pages={847--863},
  year={2021},
  doi={10.1109/TRO.2020.3036618}
}

@article{goury2018fast,
  title={Fast, Generic, and Reliable Control and Simulation of Soft Robots Using Model Order Reduction},
  author={Goury, Olivier and Duriez, Christian},
  journal={IEEE Transactions on Robotics},
  volume={34},
  number={6},
  pages={1565--1576},
  year={2018},
  doi={10.1109/TRO.2018.2861900}
}

@article{sadati2017control,
  title={Control Space Reduction and Real-Time Accurate Modeling of Continuum Manipulators Using Ritz and Ritz--Galerkin Methods},
  author={Sadati, S. M. Hadi and Naghibi, S. Elnaz and Walker, Ian D. and Althoefer, Kaspar and Nanayakkara, Thrishantha},
  journal={IEEE Robotics and Automation Letters},
  volume={3},
  number={1},
  pages={328--335},
  year={2017}
}

@article{peskin2002immersed,
  title={The Immersed Boundary Method},
  author={Peskin, Charles S.},
  journal={Acta Numerica},
  volume={11},
  pages={479--517},
  year={2002},
  doi={10.1017/S0962492902000077}
}

@inproceedings{lee2023aquarium,
  title={Aquarium: A Fully Differentiable Fluid-Structure Interaction Solver for Robotics Applications},
  author={Lee, Jeong Hun and Michelis, Mike Y. and Katzschmann, Robert and Manchester, Zachary},
  booktitle={2023 IEEE International Conference on Robotics and Automation (ICRA)},
  pages={11272--11279},
  year={2023},
  doi={10.1109/ICRA48891.2023.10161494}
}

@incollection{turek2006proposal,
  title={Proposal for Numerical Benchmarking of Fluid-Structure Interaction between an Elastic Object and Laminar Incompressible Flow},
  author={Turek, Stefan and Hron, Jaroslav},
  booktitle={Fluid-Structure Interaction},
  series={Lecture Notes in Computational Science and Engineering},
  volume={53},
  pages={371--385},
  year={2006},
  publisher={Springer},
  doi={10.1007/3-540-34596-5_15}
}

@article{taira2007immersed,
  title={The Immersed Boundary Method: A Projection Approach},
  author={Taira, Kunihiko and Colonius, Tim},
  journal={Journal of Computational Physics},
  volume={225},
  number={2},
  pages={2118--2137},
  year={2007},
  doi={10.1016/j.jcp.2007.03.005}
}

@article{angelidis2025sph,
  title={A Smoothed Particle Hydrodynamics Framework for Fluid Simulation in Robotics},
  author={Angelidis, Emmanouil and Arreguit, Jonathan and Bender, Jan and Berggold, Patrick and Liu, Ziyuan and Knoll, Alois and Crespi, Alessandro and Ijspeert, Auke J.},
  journal={Robotics and Autonomous Systems},
  volume={185},
  pages={104885},
  year={2025},
  doi={10.1016/j.robot.2024.104885}
}

@inproceedings{lee2025unifiedframeworksimulatingstronglycoupled,
  title={Realizing Robotic Swimming with Unified Fluid-Robot Multiphysics},
  author={Lee, Jeong Hun and Hu, Junzhe and Kwok, Sofia and Majidi, Carmel and Manchester, Zachary},
  booktitle={Proceedings of Robotics: Science and Systems},
  year={2026},
  address={Sydney, Australia},
  month={July},
  doi={10.15607/RSS.2026.XXII.100},
  url={https://www.roboticsproceedings.org/rss22/p100.html}
}

@article{lin2019softswimmer,
  title={A Fluid--Structure Interaction Study of Soft Robotic Swimmer Using a Fictitious Domain/Active-Strain Method},
  author={Lin, Zhaowu and Hess, Andrew and Yu, Zhaosheng and Cai, Shengqiang and Gao, Tong},
  journal={Journal of Computational Physics},
  volume={376},
  pages={1138--1155},
  year={2019},
  doi={10.1016/j.jcp.2018.10.015}
}

@article{xavier2023softactuator,
  title={Modeling of Soft Fluidic Actuators Using Fluid--Structure Interaction Simulations with Underwater Applications},
  author={Xavier, Matheus S. and Harrison, Simon M. and Howard, David and Yong, Yuen K. and Fleming, Andrew J.},
  journal={International Journal of Mechanical Sciences},
  volume={255},
  pages={108437},
  year={2023},
  doi={10.1016/j.ijmecsci.2023.108437}
}

@article{zhang2022fishrobot,
  title={Numerical Study of the Fish-like Robot Swimming in Fluid with High Reynolds Number: Immersed Boundary Method},
  author={Zhang, Jun and Lv, Zhichao and Hua, Haobo and Zhang, Chunming and Yu, Haiyang and Jiao, Yanmei},
  journal={Actuators},
  volume={11},
  number={6},
  pages={158},
  year={2022},
  doi={10.3390/act11060158}
}

@article{griffith2020immersed,
  title={Immersed Methods for Fluid--Structure Interaction},
  author={Griffith, Boyce E. and Patankar, Neelesh A.},
  journal={Annual Review of Fluid Mechanics},
  volume={52},
  number={1},
  pages={421--448},
  year={2020},
  doi={10.1146/annurev-fluid-010719-060228}
}

@article{uhlmann2005directforcing,
  title={An Immersed Boundary Method with Direct Forcing for the Simulation of Particulate Flows},
  author={Uhlmann, Markus},
  journal={Journal of Computational Physics},
  volume={209},
  number={2},
  pages={448--476},
  year={2005},
  doi={10.1016/j.jcp.2005.03.017}
}

@article{tschisgale2020immersed,
  title={An Immersed Boundary Method for the Fluid--Structure Interaction of Slender Flexible Structures in Viscous Fluid},
  author={Tschisgale, Silvio and Fr{\"o}hlich, Jochen},
  journal={Journal of Computational Physics},
  volume={423},
  pages={109801},
  year={2020},
  doi={10.1016/j.jcp.2020.109801}
}

@inproceedings{liu2022fishgym,
  title={{FishGym}: A High-Performance Physics-Based Simulation Framework for Underwater Robot Learning},
  author={Liu, Wenji and Bai, Kai and He, Xuming and Song, Shuran and Zheng, Changxi and Liu, Xiaopei},
  booktitle={2022 IEEE International Conference on Robotics and Automation (ICRA)},
  pages={6268--6275},
  year={2022},
  doi={10.1109/ICRA46639.2022.9812066}
}

@article{rus2015design,
  author  = {Rus, Daniela and Tolley, Michael T.},
  title   = {Design, Fabrication and Control of Soft Robots},
  journal = {Nature},
  volume  = {521},
  number  = {7553},
  pages   = {467--475},
  year    = {2015}
}

@article{westerweel2013piv,
  author  = {Westerweel, Jerry and Elsinga, Gerrit E. and Adrian, Ronald J.},
  title   = {Particle Image Velocimetry for Complex and Turbulent Flows},
  journal = {Annual Review of Fluid Mechanics},
  volume  = {45},
  pages   = {409--436},
  year    = {2013},
  doi     = {10.1146/annurev-fluid-120710-101204}
}

@article{tekinalp2025self,
  title={Self-propelling, soft, and slender structures in fluids: Cosserat rods immersed in the velocity--vorticity formulation of the incompressible Navier--Stokes equations},
  author={Tekinalp, Arman and Bhosale, Yashraj and Cui, Songyuan and Chan, Fan Kiat and Gazzola, Mattia},
  journal={Computer Methods in Applied Mechanics and Engineering},
  volume={440},
  pages={117910},
  year={2025},
  publisher={Elsevier}
}

@ARTICLE{11685325,
  author={Yang, Fangju and Yang, Hang and Alsarraj, Ibrahim and Wang, Yuhao and Zhang, Zhegnqiang and Wu, Ke},
  journal={IEEE Robotics and Automation Letters}, 
  title={Lightweight Dynamic Modeling of Cable-Driven Continuum Robots Based on Actuation-Space Energy Formulation}, 
  year={2026},
  volume={11},
  number={11},
  pages={12487-12494},
  doi={10.1109/LRA.2026.3732908}}

@article{min2007underrelaxation,
  author  = {Min, C. H. and Tao, W. Q.},
  title   = {An under-relaxation factor control method for
             accelerating the iteration convergence of flow
             field simulation},
  journal = {Engineering Computations},
  year    = {2007},
  volume  = {24},
  number  = {8},
  pages   = {793--813},
  doi     = {10.1108/02644400710833314}
}

@article{li2015improved,
  title={An improved convergence criterion based on
         normalized residual for heat transfer and
         fluid flow numerical simulation},
  author={Li, Jingfa and Yu, Bo and Zhang, Xinyu
          and Wang, Yi},
  journal={International Journal of Heat and Mass Transfer},
  volume={91},
  pages={246--254},
  year={2015},
  publisher={Elsevier},
  doi={10.1016/j.ijheatmasstransfer.2015.07.106}
}

@article{hicks2015model,
  title={Is my model good enough? Best practices for
         verification and validation of musculoskeletal
         models and simulations of movement},
  author={Hicks, Jennifer L and Uchida, Thomas K
          and Seth, Ajay and Rajagopal, Apoorva
          and Delp, Scott L},
  journal={Journal of Biomechanical Engineering},
  volume={137},
  number={2},
  pages={020905},
  year={2015},
  publisher={ASME},
  doi={10.1115/1.4029304}
}

@article{hou2012numerical,
  title={Numerical methods for fluid-structure interaction---a review},
  author={Hou, Gene and Wang, Jin and Layton, Anita},
  journal={Communications in Computational Physics},
  volume={12},
  number={2},
  pages={337--377},
  year={2012},
  doi={10.4208/cicp.291210.290411s}
}

\end{document}